%% file: root.tex
\documentclass[letterpaper, 10 pt, conference]{ieeeconf}  

\IEEEoverridecommandlockouts                              

\def\shrug{\texttt{\raisebox{0.75em}{\char`\_}\char`\\\char`\_\kern-0.5ex(\kern-0.25ex\raisebox{0.25ex}{\rotatebox{45}{\raisebox{-.75ex}"\kern-1.5ex\rotatebox{-90})}}\kern-0.5ex)\kern-0.5ex\char`\_/\raisebox{0.75em}{\char`\_}}}
\usepackage{graphics} 
\usepackage{epsfig} 
\usepackage{mathptmx} 
\usepackage{times} 
\usepackage{amsmath} 
\usepackage{amssymb}  
\usepackage{color}
\usepackage{float}
\usepackage{cite}
\usepackage{svg}
\usepackage{titlesec}
\usepackage{graphicx}
\usepackage{subcaption}
\usepackage{caption}
\usepackage{pdflscape}
\usepackage{textcomp}\usepackage{gensymb}
\usepackage{booktabs}
\usepackage{array}
\usepackage{multirow}
\usepackage{colortbl}
\usepackage[dvipsnames]{xcolor}
\definecolor{black}{rgb}{0,0,0}
\definecolor{white}{rgb}{1,1,1}
\definecolor{darkred}{rgb}{0.5,0,0}
\definecolor{darkgreen}{rgb}{0,0.5,0}
\definecolor{darkblue}{rgb}{0,0,0.5}
\usepackage{nicefrac}
\usepackage{upgreek}
\usepackage{isomath}
\usepackage{fancyhdr}

\usepackage{units}
\usepackage{rotating}
\usepackage{url}
\usepackage{dblfloatfix}
\usepackage{makecell}
\usepackage[
    colorlinks=true,
    urlcolor=blue,
    linkcolor=black,
    citecolor=black
]{hyperref}
\usepackage[nameinlink,noabbrev]{cleveref}
\usepackage{tikz}

\title{\LARGE \bf
Distillation-Based CTDE for Collaborative Transportation of Unknown Objects Across Team Sizes with Local Collision Avoidance}

\author{Francesca Bray, Cesar Cadena, Marco Hutter
\thanks{This work was supported by the Luxembourg National Research Fund (Ref. 18990533), and the Swiss National Science Foundation (Ref. 200021E\_229503).
This project has received funding from the European Union’s Horizon Europe Framework Programme under grant agreement No 101121321.
This work has been conducted as part of ANYmal Research, a community to advance legged robotics. 
All authors are with the Robotic Systems Lab, ETH Zurich, Switzerland. Email: {\tt\small frbray@ethz.ch}.}%
\thanks{We thank William Talbot for his invaluable support.}%
}

\newcommand\copyrighttext{%
	\footnotesize \textcopyright This work has been submitted to the IEEE for possible publication. Copyright may be transferred without notice, after which this version may no longer be accessible.}
\newcommand{\copyrightnotice}{%
    \begin{tikzpicture}[remember picture,overlay]
        \node[anchor=south,yshift=10pt]
        at (current page.south) {%
            \parbox{\textwidth}{\copyrighttext}%
        };
    \end{tikzpicture}%
}

\begin{document}
\raggedbottom

\maketitle
\copyrightnotice
\setlength{\abovedisplayskip}{2pt plus 1pt minus 1pt}
\setlength{\belowdisplayskip}{2pt plus 1pt minus 1pt}
\setlength{\abovedisplayshortskip}{0pt plus 1pt}
\setlength{\belowdisplayshortskip}{2pt plus 1pt minus 1pt}
\pagestyle{empty}

\input{chapters/abstract}
\input{chapters/intro}
\input{chapters/method}
\input{chapters/results}
\input{chapters/conclusions}
\bibliographystyle{IEEEtran}
\bibliography{bibliography/references}

\input{chapters/appendix}

\end{document}

%% file: chapters/abstract.tex
\begin{abstract}
Collaborative carrying is a fundamental activity in everyday life and across a wide range of professional settings. 
Automating this task with coordinated robot teams can reduce human physical effort and exposure to hazardous working conditions.
A key challenge is transporting payloads of diverse shapes and sizes with a varying number of agents while avoiding collisions with the surrounding environment.
To address generalisation to unseen payloads, scalability in the team size, and collision avoidance, we propose a Centralised Training with Decentralised Execution (CTDE) algorithm based on teacher-student distillation.
A centralised \textit{teacher} with full-system observations is trained in simulation on a set of two-robot systems carrying bars of different lengths to learn coordinated obstacle-aware behaviour.
This policy is then frozen and distilled into a single weight-shared \textit{ego-agent} \textit{student} that is executed independently on each robot.
During deployment, each of the $N\geq2$ agents relies only on local onboard observations, including the motion and bearing of the \textit{object reference point}.
Simulation experiments demonstrate scalability to teams of up to $N=10$ robots and generalisation to unknown payloads without pre-specified offsets between the agents' mounting points and the \textit{object reference point}.
Hardware experiments with two and three quadrupedal robots in cluttered environments validate transfer to the real world.
We compare our method against Multi-Agent PPO (MAPPO) and a fully centralised controller that is restricted to its $N=2$ training configuration.
In simulated experiments with $N>2$, we achieve 100\% success across all evaluated baseline scenarios, while MAPPO achieves success rates of 76\% and 35\% in the two $N=3$ scenarios and fails all $N=4$ trials due to collisions with nearby obstacles.

\textit{Index Terms} - Multi-Agent Reinforcement Learning, Collaborative Transportation, Obstacle Avoidance. 
\end{abstract}


%% file: chapters/intro.tex
\section{Introduction and Related Works}

Collaborative carrying is a common activity in human societies, required whenever an object cannot be transported by a single person.
It is routine on construction sites, where items such as windows, planks and tools are moved from a storage area to the place where they are installed.
It is equally relevant in search and rescue, where the payload and the environment are known only at intervention time.
Delegating these tasks to robot teams can reduce the physical burden on people and their exposure to hazardous environments.
A robotic team performing this task must coordinate its agents’ motion and exhibit sufficient compliance to limit internal forces on the payload while avoiding collisions with the surroundings.
It must also accommodate payloads of different shapes and sizes and remain applicable to different team sizes, according to robot availability, payload weight and space constraints.

Coordinated locomotion has been studied extensively in obstacle-free environments.
\textit{Model-based} approaches describe the team through the holonomic constraints imposed by the carried object and stabilise the resulting coupled dynamics~\cite{quadruped_with_arms, quadruped_cent_dis_approaches, Vincenti-RSS-23}, or coordinate the agents through an impedance architecture that assumes the object trajectory to be collision-free and provided externally~\cite{hirche1}.
\textit{Learning-based} approaches learn coordination directly and use domain randomisation for robustness to unmodelled effects~\cite{anymal_b_raisim, quadruped_tethered, push_hierarchical}.
\begin{figure}[t]
    \centering
    \includegraphics[width=\columnwidth]{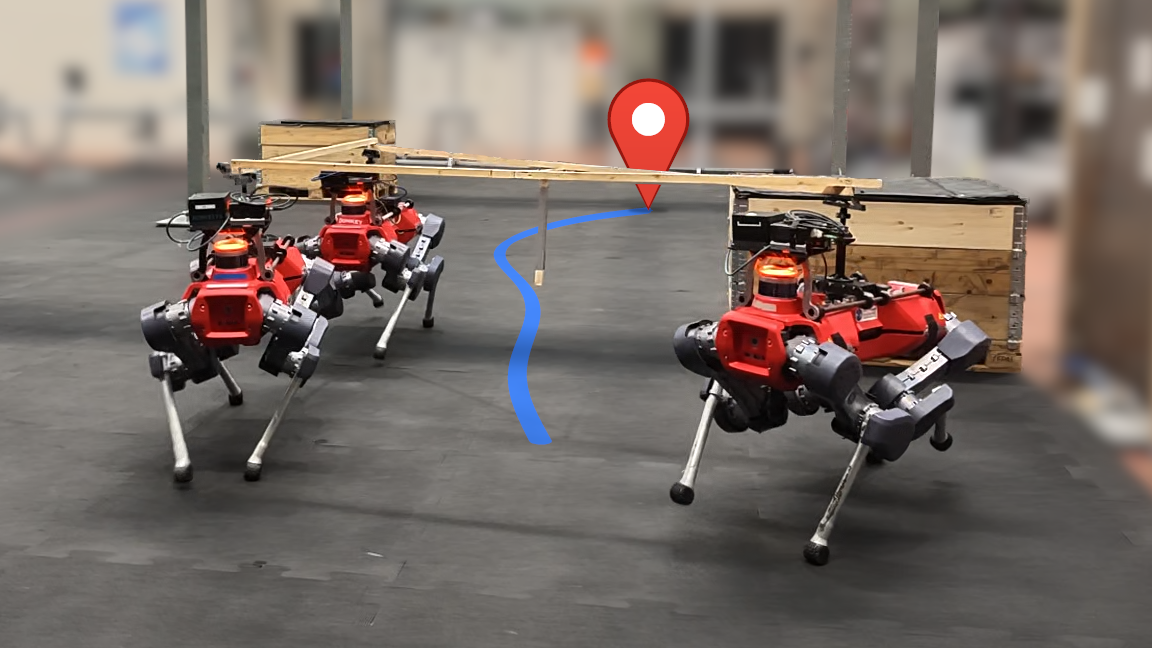}
    \caption{Three agents collaboratively carrying a triangular frame unseen during training while avoiding two obstacles.}
    \label{fig:teaser}
\end{figure}

\begin{figure*}[t]
    \centering
    \includegraphics[width=\textwidth]{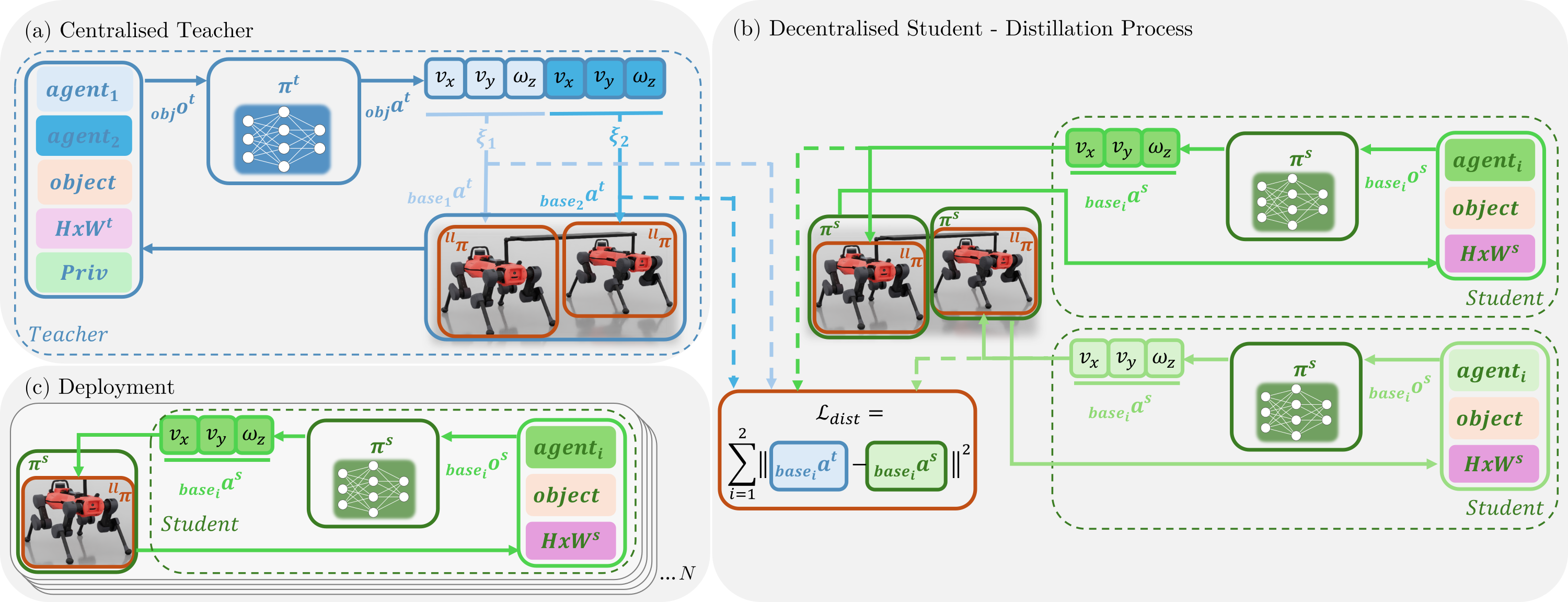}
    \caption{(a) Centralised \textit{teacher} jointly controlling both agents.
    (b) On-policy distillation: two shared-weight \textit{student} instances control the robots and learn from the frozen \textit{teacher}'s per-agent actions.
    (c) Deployment: each robot independently executes the \textit{student} using local observations.
    High-level superscripts are omitted; $\xi_i \equiv \xi_{base_i,obj}$ denotes the unit quaternion representing the rotation from the \textit{object} frame to the $base_i$ frame.}
    \label{fig:method}
\end{figure*}

Obstacle avoidance is most often delegated to a planner supplied with obstacle positions and dimensions, either analytically~\cite{control_barrier_function, Vincenti-RSS-23, florian_jrc} or through a prerecorded map~\cite{push_obstacle_RRT_planner, obstacles_2d_DRL}.
The formation optimisation in~\cite{javier} also accounts for moving obstacles, but still relies on externally supplied obstacle information.
Onboard sensing is used in~\cite{obstacles_cnn}, where a CNN-based Q-learning framework selects among three manually defined high-level motion types, requiring coordination strategies to be specified beforehand.
Finally,~\cite{bray} uses an onboard elevation map for real-time collision avoidance, but is restricted to two agents carrying a bar-shaped object.

Adaptability to payloads of different shapes and sizes has been addressed through explicit modelling and online adaptation.
Optimisation- and planning-based methods represent the payload explicitly~\cite{Vincenti-RSS-23, ccma, florian_jrc, javier}, requiring its geometry to be specified for each new object.
Adaptive controllers instead estimate unknown parameters online, but require access to the payload velocity at its centre of mass~\cite{mini_wheeled}, inter-robot communication for motion synchronisation~\cite{hirche2}, or known grasp locations and communication of force-capacity shortfalls~\cite{multi_arms}.


Scalability in the number of agents has been demonstrated in~\cite{biped} and~\cite{decPLM}.
In~\cite{biped}, a shared recurrent policy is trained with Independent PPO (IPPO)~\cite{ippo} on teams of up to three agents and deployed independently on each robot, without inter-robot communication.
However, each robot observes its attachment position relative to the carrier control point, assumed known from the mechanical layout.
The work in~\cite{decPLM} extends this approach to legged mobile manipulators using MAPPO~\cite{mappo} with asymmetric critics and shared actors.
A policy trained on two-robot systems scales to ten robots in simulation and four on hardware.
For each new payload, the method requires a contact frame to be defined for every robot and its offset from the payload root frame to be specified in advance.

MAPPO, used in~\cite{decPLM}, is one approach within the CTDE paradigm, in which team-level information is available during training and each robot acts on local observations at deployment~\cite{ctde-survey}.
Distillation provides another way to train decentralised policies within this paradigm.
CTEDD~\cite{ctedd} first trains globally informed per-agent policies, then distils them into locally executable policies using previously collected trajectories.
CTDS~\cite{ctds} instead trains teacher and student concurrently on teacher-generated rollouts.
Its teacher uses a value-mixing network, while the shared student matches the teacher's per-agent Q-values.
Neither work investigates whether the learned policies generalise to different team sizes without retraining.

The contributions of this paper are twofold.
First, we present a method-agnostic formulation for transporting payloads with geometries unseen during training while performing online local collision avoidance.
The formulation uses online observations of a shared payload reference point, without requiring prior knowledge of payload geometry or mounting offsets.
We validate this with both MAPPO and our proposed method, introduced below.
Second, we propose a teacher-student distillation-based CTDE algorithm that achieves higher success rates and more reliable collision avoidance than MAPPO in the evaluated cluttered environments.
We validate these contributions on hardware with teams of $N=2$ and $N=3$ agents carrying payloads of different geometries.
In simulation, we demonstrate transfer to teams as large as $N=10$, although the maximum team size to which the policy can generalise has not been determined.
We systematically compare our method with MAPPO and a fully centralised baseline in terms of command tracking, inter-agent coordination, and task completion, finding that only our method achieves 100\% success in every evaluated baseline scenario.

%% file: chapters/method.tex
\section{Method}

\subsection{Problem Statement}
\label{sec:prob-statement}
In this paper we address the problem of collaborative carrying of unknown objects with local collision avoidance for a team of $N$ robots, with $N \geq 2$.
Each agent is connected to the carried object via a ball joint that allows independent yaw rotation underneath it, together with limited roll and pitch motion, to allow non-synchronised locomotion between the agents and introduce compliance in the mechanism.

We formulate the problem as the search for a single-agent controller $\pi^s$ that, at each time step $t$, maps the proprioceptive observations $\mathbf{o}_i(t)$ and exteroceptive observations $\mathbf{z}_i(t)$ of agent $i$ to joint-level actions $\textbf{a}_i(t)$,
\begin{equation}
    \mathbf{a}_i(t) = \pi^s\big(\mathbf{o}_i(t), \mathbf{z}_i(t)\big), \qquad i = 1, \dots, N .
\end{equation}
We define the \textit{object reference point} as any point rigidly attached to the payload and lying inside its convex hull.
It is not required to coincide with the centroid or with the centre of mass of the object, nor to be equidistant from the agents.
The proprioceptive observations $\mathbf{o}_i(t)$ include the \textit{object reference point} velocities, $v_{obj,xy}$ and $\omega_{obj,z}$, 
the planar linear velocity $v_{base_i,xy}$ and yaw rate $\omega_{base_i,z}$ of agent $i$'s base,
together with the bearing angle $\theta_i$ between the \textit{object reference point} and \textit{ego-agent} $base_i$.
The exteroceptive observations $\mathbf{z}_i(t)$ consist of an elevation map of the surroundings of the \textit{ego-agent} $i$, of dimensions $H \times W^s$ and resolution $h_{res}$, which is flattened into the vector $\mathbf{z}_i(t) \in \mathbb{R}^{H \times W^s}$.

To address this problem, our formulation combines training on two-agent systems carrying bars of varying lengths with local observations of payload motion.
The resulting policy transfers to teams of size $N>2$ without retraining or requiring explicit payload geometry or mounting offsets at deployment.
We instantiate this formulation using the hierarchical teacher-student architecture shown in Fig.~\ref{fig:method}.

Throughout this work, we use the notation $^{hl}_b x_a^s$ to denote the variable $x$ of frame $a$ expressed in the reference frame $b$.
The left superscript distinguishes between \textit{high-level} ($hl$) and \textit{low-level} ($ll$) quantities.
As introduced later in Sec.~\ref{sec:policy-architecture}, a teacher-student architecture is implemented, and we use the right superscript to distinguish between the \textit{teacher} ($t$) and \textit{student} ($s$) controllers.
Parameter values for this section are listed in Table~\ref{tab:method-parameters} in the Appendix.

\subsection{Policy Architecture}
\label{sec:policy-architecture}

To enable collaborative carrying across team sizes, we propose a CTDE method that uses on-policy distillation of a centralised \textit{teacher} to learn a shared \textit{student} policy that each robot can execute independently using local observations.
In the following we describe the proposed method, including the structures of both \textit{teacher} and \textit{student} networks.

\subsubsection{Teacher}
\label{sec:teacher-mdp}
The \emph{teacher} network $\pi^t$ inherits the centralised hierarchical architecture of the work presented in~\cite{bray}, which we summarise here and to which we refer the interested reader for details.
The controller comprises two nested layers, as shown in Fig. \ref{fig:method}(a).
The \emph{low level} consists of two identical, frozen locomotion policies $^{ll}\pi$, one per agent, each tracking an $SE(2)$ twist command expressed in the agent \textit{base} frame and producing joint-level actions executed by a joint-space PD controller.
The \emph{high level} consists of a single centralised policy $^{hl}\pi^t$, trained with PPO~\cite{ppo}.
We express its observations in an \textit{object} frame centred at the \textit{object reference point}, with its $y$-axis aligned with the bar.
These observations include the \textit{object} and agents' \textit{base} linear and angular velocities, 
the relative yaw angles between the \textit{object} and each agent \textit{base}, 
the commanded velocity direction and the previous action.
These proprioceptive terms are concatenated with an elevation map of size $H \times W^t$ centred on and aligned with the \textit{object} frame, which constitutes the only source of information about the surroundings.
The \textit{teacher}, in addition to the observations used in \cite{bray}, observes a set of \textit{privileged} quantities, 
which are available in simulation but cannot be estimated onboard: 
the bar length $l$, the position of the bar centre of mass, and a proxy for the internal forces acting on the object $\delta_{int}$.
Since the agents are connected to the bar via a spherical joint, the interaction they exert on each other is carried entirely by the linear part of their motion.
As a proxy for internal forces, we therefore use the disagreement between the two agents' commanded velocities along the bar axis, which coincides with the $y$ axis of the \textit{object} frame:
\begin{equation}
    \delta_{int} = {}^{hl}_{obj}v^t_{y_{base_1}} - {}^{hl}_{obj}v^t_{y_{base_2}}.
    \label{eq:int-force-proxy-teacher}
\end{equation}

The $6$D action space stacks the per-agent velocity commands expressed in the \textit{object} reference frame:
\begin{equation}
    _{obj}^{hl}\mathbf{a}^t_{base_{1,2}} = \left(^{hl}_{obj}(v_x,v_y,\omega_z)^t_{base_1},\, ^{hl}_{obj}(v_x,v_y,\omega_z)^t_{base_2}\right)
\end{equation}
and coincides with the \textit{low-level} velocity commands rotated into the \textit{object} frame.

Training takes place on flat terrain populated by box-shaped obstacles of varying sizes.
Their density determines the difficulty of a game-inspired curriculum~\cite{nikita_minutes}, in which each system is promoted or demoted according to the fraction of its assigned path traversed.
Commands are obtained from randomly sampled paths that are guaranteed to be feasible for a single agent only.
At each step, the command $_{obj}^{hl}\mathbf{c}_{obj}^t$ is the direction from the current \textit{object} position to the next waypoint, 
expressed in the $xy$-plane of the \textit{object} frame.

From the reward function of \cite{bray} we removed the \emph{Align Object to Command} reward, as it encodes the assumption of a bar-shaped payload.
The command-tracking reward, the penalty for proximity to obstacles, and the penalty on $\delta_{int}$ remain unchanged.
The latter discourages opposing velocity commands along the bar, helping to limit internal forces.
Episodes terminate when an agent’s base is too low or excessively tilted.

Finally, unlike \cite{bray}, the \textit{teacher} network is trained on a population of systems whose bar length is sampled from the discrete set $\{l_1, l_2, l_3, l_4\}$, preventing the policy from specialising to a single object geometry.
The \textit{object reference point} is always placed at the midpoint of the bar, 
but the centre of mass of the payload is displaced from it along the bar axis by a random offset.
For a bar of length $l_j$, this offset is drawn from a uniform distribution over $[d_j^{\min}, d_j^{\max}]$, with $j = 1, \dots, 4$, so that the admissible displacement scales with the sampled geometry.

The network outputs a bounded action through a \textit{tanh} nonlinearity followed by a fixed scaling factor $\alpha_{tanh}$, as explained in \cite{bray}.

\subsubsection{Student}
\label{sec:student}
The \textit{student} network also uses a hierarchical controller and reuses the \textit{low-level} locomotion policy $^{ll}\pi$ from \textit{teacher} training.
The \emph{high-level student} network $^{hl}\pi^s$ is a decentralised policy responsible for controlling a single \textit{ego-agent} $i$ (Fig.~\ref{fig:method}(c)).

The \textit{high-level} observations are expressed in the \textit{ego-agent} base frame $base_i$, $i=1, \dots, N$ and comprise 
the \textit{object reference point} linear velocity in the $xy$-plane and its yaw rate $_{base_i}(v_x,v_y,\omega_z)_{obj}$; 
the \textit{ego-agent} base velocities $_{base_i}(v_x,v_y,\omega_z)_{base_i}$; 
the commanded velocity direction of the \textit{object reference point} in the $base_i$ frame: $_{base_i}^{hl}\textbf{c}^s_{obj}$; 
the last action applied by the \textit{ego-agent}, $_{base_i}^{hl}\mathbf{a}^s_{base_i}(t-1)$; 
and the bearing angle $\theta_i$ between the \textit{object reference point} and the \textit{ego-agent} $base_i$ frame.
The bearing $\theta_i$ replaces the relative yaw observed by the \textit{teacher}, and it is computed directly from online onboard point detections, without requiring estimation of the \textit{object} frame orientation.
Finally, the height scan of size $H\times W^s$, centred on and aligned with the \textit{ego-agent} $base_i$ frame, is observed.
The \textit{student} therefore has no access to the other agent's observations nor to the privileged information available to the \textit{teacher}.
All observation terms are corrupted with noise during distillation, which improves the robustness of the policy to the state-estimation and perception errors encountered on hardware.

The \textit{high-level} actions are the desired linear and angular velocities of the \textit{ego-agent} \textit{base} expressed in its own frame: $_{base_i}^{hl}\mathbf{a}^s_{base_i} = _{base_i}(v_x,v_y,\omega_z)_{base_i}, i=1, \dots, N$.

\subsubsection{Distillation Process}
As introduced in Sec. \ref{sec:policy-architecture}, we obtain the \textit{high-level student} controller $^{hl}\pi^s$ via a modified distillation approach depicted in Fig. \ref{fig:method}(b).
We distil a single \textit{teacher} network, which commands the whole system jointly, 
into a single weight-shared \textit{student} that controls a single \textit{ego-agent}.
The distillation is carried out \emph{on-policy}, in the sense of DAgger~\cite{dagger}: at every step the actions applied to the environment are those produced by the two \textit{student} network instances $^{hl}\pi^s$, and the frozen \textit{teacher} is queried at the resulting states in order to provide the regression targets.
Both \textit{student} instances act simultaneously, so the data reflects the closed-loop dynamics of the decentralised execution.
The regression targets are obtained by splitting the $6$D \textit{teacher} output into per-agent actions and rotating each into its $base_i$ frame:
\begin{equation}
    {}^{hl}_{\mathrm{base}_i}\mathbf{a}^{t}_{base_i}
    = \xi_{\mathrm{base}_i,\,\mathrm{obj}} \hspace{1mm} \;
      {}^{hl}_{\mathrm{obj}}\mathbf{a}^{t}_{base_i},
    \qquad i = 1, 2 ,
\end{equation}
where $\xi_{b,\,a}$ is the unit quaternion representing the rotation from $a$ to $b$ frame.
Then, the distillation loss is defined as the sum of the mean squared errors (MSE) between each \textit{student} actions and the corresponding \textit{teacher} actions:
\begin{equation}
    \mathcal{L}_{dist} = \sum_{i = 1}^{2} \left\| {}^{hl}_{\mathrm{base}_i}\mathbf{a}^{t}_{base_i} - {}^{hl}_{\mathrm{base}_i}\mathbf{a}^{s}_{base_i} \right\|^2 .
    \label{eq:distillation-loss}
\end{equation}
The \textit{student} network outputs a bounded action through a \textit{tanh} nonlinearity scaled by a factor $\alpha_{tanh}$.
We distil the \textit{student} on the same set of two-robot systems used to train the \textit{teacher}, covering all four bar lengths.
The specifications of the \textit{student} network are described in Table~\ref{tab:method-parameters} in the Appendix.

%% file: chapters/results.tex
\section{Results}
\label{sec:results}


\subsection{Hardware Setup}
\label{sec:hw-setup}

On hardware, the \textit{student} policy relies only on onboard observations, obtained as described below.
Base velocities come from each robot's state estimator, while four depth cameras provide the elevation map following~\cite{cupy}.
To detect the \textit{object reference point}, we use retro-reflective spheres or a rod, which each robot identifies from the high-intensity returns in its LiDAR point cloud.
Expressing the detections in the $base_i$ frame gives the marker's planar position $\mathbf{p}_{m_i}(t) \equiv {}_{base_i}\mathbf{r}_{obj,base_i}(t)$.
By tracking this position over time, we estimate the relative planar velocity as:
\begin{equation}
    _{base_i}\mathbf{v}_{obj_{xy}}(t)
    =
    \frac{\mathbf{p}_{m_i}(t)-\mathbf{p}_{m_i}(t-1)}{\Delta t},
    \label{eq:obj-vel}
\end{equation}
where $\Delta t = 0.05\,\mathrm{s}$ is set by the $20\,\mathrm{Hz}$ execution frequency of the \textit{student} policy.
The same position measurement provides the bearing to the reference point:
\begin{equation}
    \theta_i(t)
    =
    \mathrm{atan2}\!\left(p_{m_{i},y}(t),\,p_{m_{i},x}(t)\right).
    \label{eq:obj-heading}
\end{equation}
Since the payload mounting point lies above the robot base, changes in this bearing reflect the payload's yaw rotation relative to the robot.
We therefore estimate the relative yaw rate from consecutive bearing measurements:
\begin{equation}
    _{base_i}\omega_{obj_z}(t)
    =
    \frac{
        \operatorname{wrap}\!\left(
            \theta_i(t)-\theta_i(t-1)
        \right)
    }{\Delta t},
    \label{eq:obj-omega}
\end{equation}
where $\operatorname{wrap}$ maps angular differences to $[-\pi,\,\pi)$.

Before each experiment, we initialise a common waypoint path for the \textit{object reference point}.
We first manually align the robots' headings so that the $x$-axes of their local inertial $map_i$ frames point in the same direction.
The waypoints are then specified in a temporary frame centred at the initial \textit{object reference point} and aligned with the $map_i$ axes.
Using its state estimate and marker detection, each agent transforms the waypoints once into its own $map_i$ frame.
Each robot thus stores the same physical path in its own local coordinates after a one-time frame alignment, allowing execution without ongoing shared localisation or inter-robot communication.
Following~\cite{bray}, the command $^{hl}_{base_i}\mathbf{c}^{s}_{obj}$ is the normalised planar direction from the detected \textit{object reference point} to the current target (initially the first waypoint), expressed in $base_i$.
The target advances to the next available waypoint once the \textit{object reference point} is within $d_{wp} = 0.5\,\mathrm{m}$ of the target in the $xy$-plane.

\subsection{Hardware Results}
\label{sec:hw-results}

Figures~\ref{fig:200-symm}, \ref{fig:250-asymm}, and \ref{fig:3robots} show hardware experiments involving collaborative carrying with local collision avoidance for teams of $N=2$ and $N=3$ agents.
In all experiments, the same \textit{student} policy runs independently on every robot, without retraining or parameter changes across team sizes and payload geometries.
Each agent relies on onboard observations and operates without inter-robot communication.
To quantify coordination among the agents we report the kinematic internal-force proxy $\varepsilon_{int}$. 
Intuitively, this metric quantifies disagreement between the agents' commanded velocities that cannot be explained by a common rigid-body motion of the payload.
We use a velocity-based internal-force proxy for both training and evaluation because interaction-force measurements in the IsaacSim simulator~\cite{isaaclab} are insufficiently accurate.
Because of this, we extend the command-level incompatibility $\delta_{int}$ used to train the centralised \textit{teacher} to arbitrary team sizes and payload geometries.
For each \textit{ego-agent} $i$, we express its commanded linear $xy$ velocity in the \textit{object} frame: ${}_{obj}\mathbf{v}^{*}_{{base_i}_{xy}}$,
which, for the sake of clarity, we abbreviate to $\mathbf{v}^*_i$. 
Commanded yaw rates are excluded because the ball joints transmit no yaw moment to the carried object.
We then use the commanded linear velocities of all agents to estimate the planar rigid-body twist of the payload that best fits all of them:
\begin{equation}
    \left(\mathbf{v}_{obj}^{*},\, \omega_{obj}^{*}\right) = \arg\min_{\mathbf{v}_{obj},\,\omega_{obj}} \sum_{i=1}^{N} \left\| \mathbf{v}^*_i - \left( \mathbf{v}_{obj} + \omega_{obj}\times\mathbf{r}_i \right) \right\|_2^2,
    \label{eq:twist-fit}
\end{equation}
where $(\mathbf{v}_{obj}^{*},\, \omega_{obj}^{*})$ represent the best-fit for the linear $xy$ and angular $z$ velocities for the \textit{object} frame.
$\mathbf{r}_i$ is the lever arm from the \textit{object reference point} to the mounting point of agent $i$. 
These lever arms are used only to evaluate coordination and are not inputs to the deployed controller.
The residual therefore measures the portion of the agents' commanded velocities $\mathbf{v}^*_i$ that does not contribute to the fitted planar payload twist:
\begin{equation}
    \varepsilon_{int} = \sqrt{ \frac{1}{N} \sum_{i=1}^{N} \left\| \mathbf{v}^{*}_i - \left( \mathbf{v}_{obj}^{*} + \omega_{obj}^{*}\times\mathbf{r}_i \right) \right\|_2^2 }. 
    \label{eq:int-force-proxy}
\end{equation}
Thus, $\varepsilon_{int}$ measures commanded incompatibility rather than force directly, and has units of $\mathrm{m/s}$.
Lower values indicate better command-level coordination: $\varepsilon_{int}=0$ denotes fully compatible velocity commands, whereas larger values indicate greater incompatibility.
For each hardware experiment, we report its time-averaged value.

\subsubsection{Two agents}
\begin{figure}[t]
    \centering
    \includegraphics[width=\columnwidth]{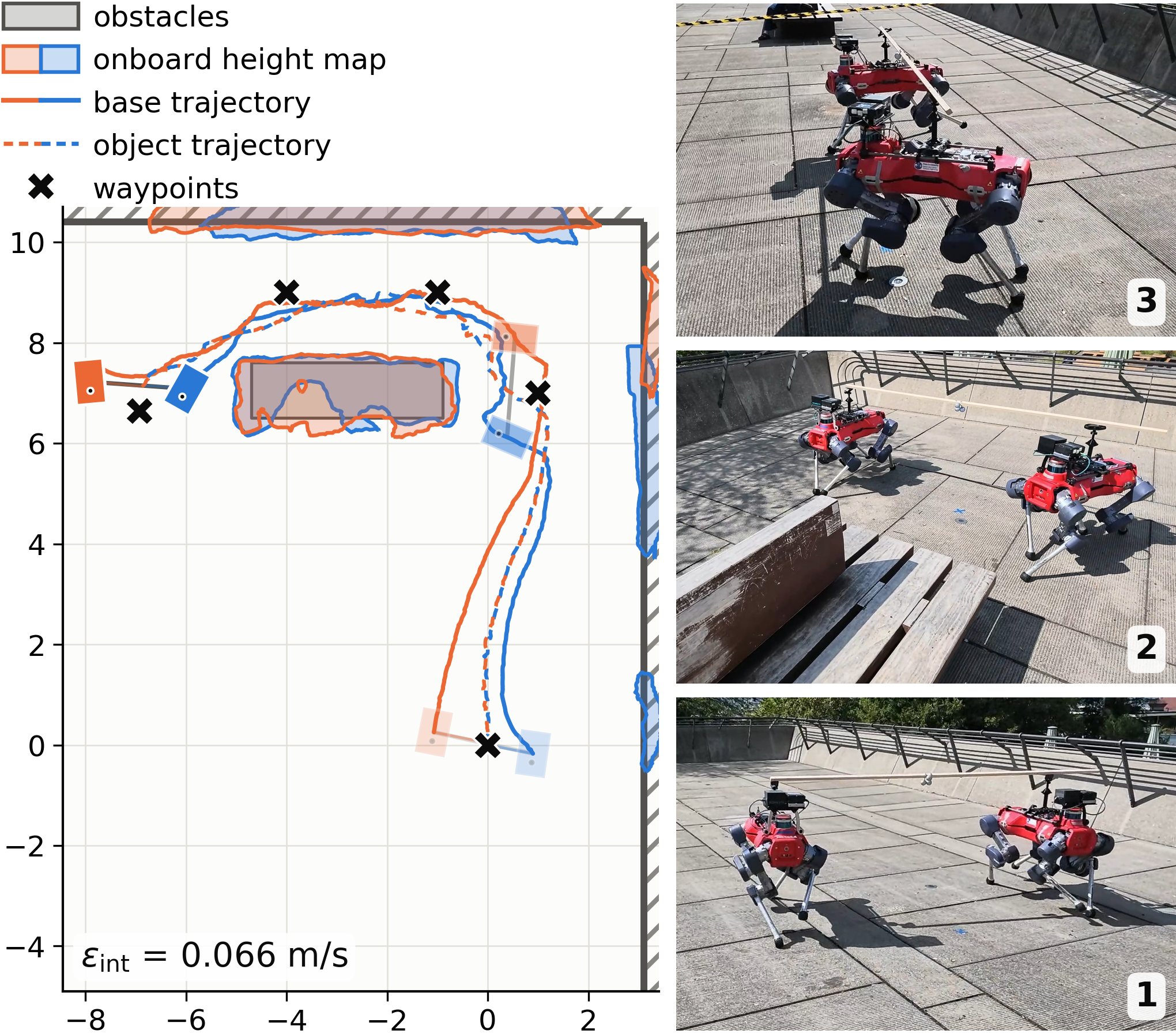}
    \caption{Two agents carry a $2.0\,\mathrm{m}$ bar with a central reference point.}
    \label{fig:200-symm}
\end{figure}
In Fig.~\ref{fig:200-symm}, two agents carry a $2.0\,\mathrm{m}$ bar with the \textit{object reference point} at its midpoint, equidistant from both agents.
This geometry matches one of the four configurations used during \textit{teacher} training and \textit{student} distillation.
The team navigates an outdoor environment containing a bench and surrounding walls.
It reorients the payload to negotiate the corner at the upper right of the plot, traverses the corridor between the bench and the wall, and returns to the open area.
The three snapshots are taken from the full video provided in the supplementary material, while the trajectory visualisation is reconstructed solely from onboard recordings.
Solid coloured lines show the agents' trajectories, and coloured dashed lines show their estimates of the \textit{object reference point} trajectory, obtained by detecting a reflective marker.
Grey regions indicate obstacles, while coloured overlays show the corresponding elevation-map observations.
Discretisation of the elevation map can inflate the apparent obstacle boundaries by up to one grid cell in the worst case, corresponding to its spatial resolution of $h_{res} = 0.30\,\mathrm{m}$.
The mean internal-force proxy $\varepsilon_{int}$ over this experiment is $0.066\,\mathrm{m/s}$, as shown in both Fig. \ref{fig:200-symm} and Table \ref{tab:hw-eps}.

\begin{figure}[t]
    \centering
    \includegraphics[width=\columnwidth]{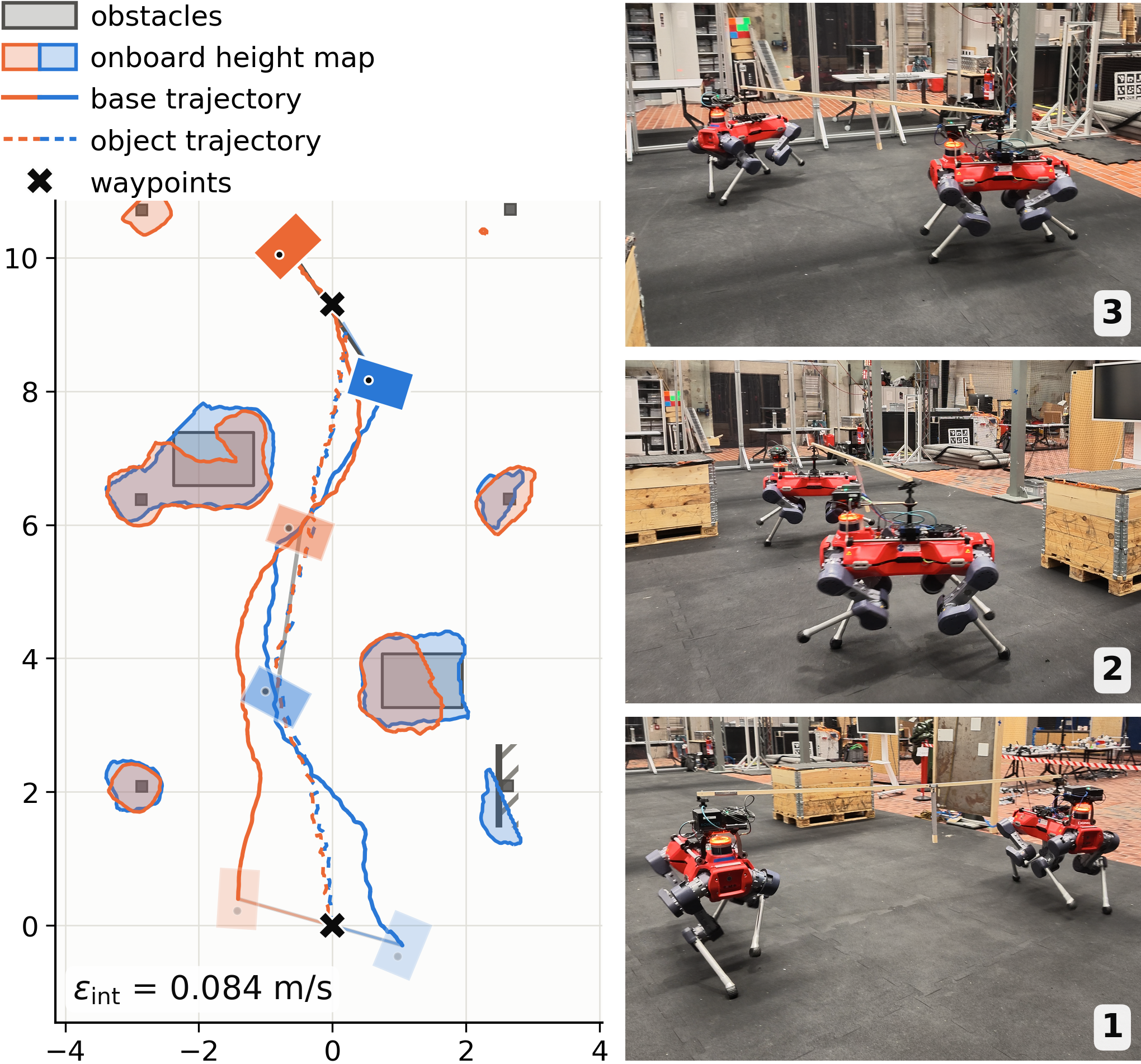}
    \caption{Two agents carry a $2.5\,\mathrm{m}$ bar with an asymmetrically placed reference point.}
    \label{fig:250-asymm}
\end{figure}

Figure~\ref{fig:250-asymm} shows two agents carrying a $2.5\,\mathrm{m}$ bar with an asymmetrically placed \textit{object reference point}.
Although this bar length is included in training and distillation, the asymmetric reference-point placement is unseen.
The team reaches a goal located $9\,\mathrm{m}$ ahead of the initial \textit{object reference point} position while avoiding two boxes along the route, showing a mean $\varepsilon_{\mathrm{int}}$ value of $0.084\,\mathrm{m/s}$ (see Table \ref{tab:hw-eps}).
This experiment provides hardware evidence of transfer beyond the symmetric training configurations.
Transfer to unseen payloads is possible because the \textit{student} policy relies on local motion observations without requiring knowledge of the full payload geometry.
The same policy can therefore carry payloads not encountered during training whose observed linear and angular velocities of the \textit{object reference point} remain within the distribution encountered during training and distillation.

\subsubsection{Three agents}
\begin{figure}[t]
    \centering
    \includegraphics[width=\columnwidth]{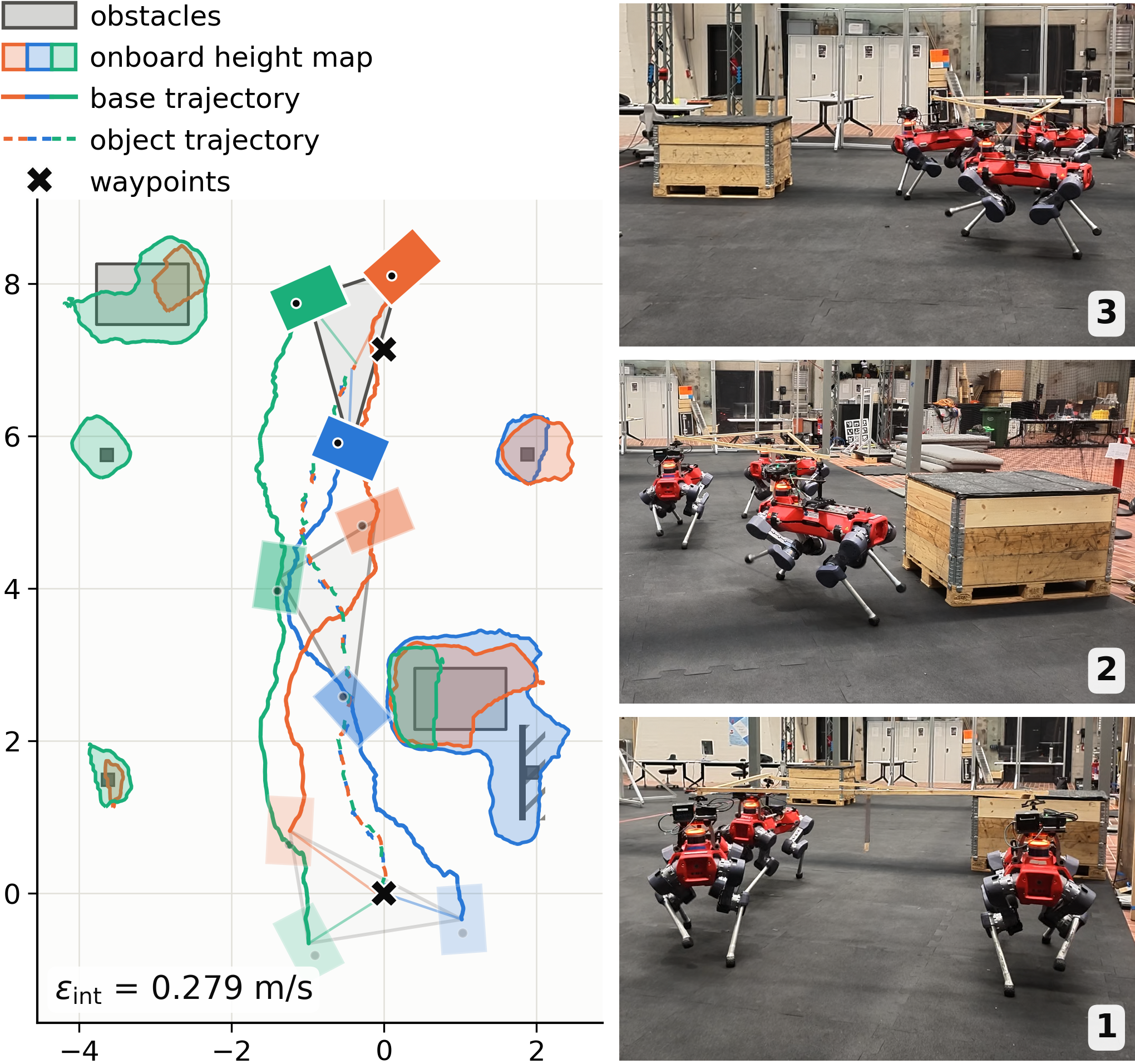}
    \caption{Three agents carry an unseen triangular frame.}
    \label{fig:3robots}
\end{figure}

For $N=3$, the agents carry a triangular frame with sides of $1.5$, $2.0$, and $2.5\,\mathrm{m}$, as shown in Fig.~\ref{fig:3robots}.
A bar is mounted perpendicular to the $2.0\,\mathrm{m}$ side at its midpoint, with a retro-reflective rod placed along it to mark the \textit{object reference point}.
The reference point is therefore not equidistant from the three mounting points.
Neither this payload geometry nor a three-agent team is ever used during \textit{teacher} training or \textit{student} distillation.
Nevertheless, the team reaches a goal located $7.0\,\mathrm{m}$ ahead of its initial position while avoiding two boxes and the pillars delimiting the workspace, with a mean $\varepsilon_{\mathrm{int}}$ of $0.279\,\mathrm{m/s}$ (see Table~\ref{tab:hw-eps}).
Along the route, the team rotates the triangular frame to maintain clearance from the surrounding obstacles, as illustrated in Fig.~\ref{fig:3robots}.
This experiment provides hardware evidence of generalisation to both an unseen payload configuration and an unseen team size.
Regarding team sizes, each \textit{ego-agent} experiences the influence of the remaining team through a resultant force at its ball-joint mounting point.
For $N>2$, this force is the superposition of the contributions from the other agents transmitted through the payload.
The form of this local mechanical interaction therefore remains the same across team sizes, helping explain coordination without explicit knowledge of the number of partners.

Table~\ref{tab:hw-eps} summarises the mean values of $\varepsilon_{\mathrm{int}}$ for both the hardware experiments discussed in this paper and the additional ones presented in the supplementary material.
These values are comparable in magnitude to those of the simulated two- and three-agent experiments reported later in Sec.~\ref{sec:baselines} (Table~\ref{tab:results}), suggesting that command-level coordination is retained during hardware deployment.
For a more direct comparison, onboard recordings of the \textit{3robots right} hardware experiment presented in the supplementary material were used to reconstruct the simulated \textit{Tri-right} scenario shown in Fig.~\ref{fig:baseline}(c).
The mean $\varepsilon_{\mathrm{int}}$ is $0.278\,\mathrm{m/s}$ on hardware, compared with a mean of $0.220\,\mathrm{m/s}$ across the $100$ simulated trials.
The higher hardware value may reflect perception and state-estimation errors.
We also demonstrate collaborative carrying with a mixed team of two robots and a human replacing the third agent, as reported in the final entry of Table~\ref{tab:hw-eps}.
This experiment illustrates the flexibility of the proposed approach to accommodate human participation when additional robots are unavailable.
Videos of all hardware experiments, including the mixed human-robot trial, are provided in the \href{https://drive.google.com/file/d/1qXyE1GuVae_YbWmUPaglXLWay1kzT-n2/view?usp=drive_link}{supplementary material}.
Experiments with $N>3$ are shown in simulation only, due to the limited availability of identical robots.

\begin{table}[t]
\centering
\setlength{\tabcolsep}{3pt}
\caption{Mean $\varepsilon_{\mathrm{int}}$ [m/s] of all the hardware experiments completed.
Experiments marked with an asterisk are discussed in the main text; the others are presented in the supplementary material.
The two values for \textit{3robots boxes} correspond to two separate trials.}
\label{tab:hw-eps}
\begin{tabular}{lc | @{\hspace{12pt}}lc}
\toprule
\toprule
Exp. & $\varepsilon_{\mathrm{int}}$ & Exp. & $\varepsilon_{\mathrm{int}}$ \\
\midrule
\midrule
200cm-symm outdoor *  & 0.066 & 3robots boxes I* / II  & 0.279 / 0.245 \\
200cm-symm indoor    & 0.078 &  3robots left  & 0.210   \\
250cm-asymm corridor & 0.099 & 3robots right & 0.278 \\
250cm-asymm boxes *   & 0.084 & 2robots 1human & - \\
\bottomrule
\bottomrule
\end{tabular}
\end{table}

\subsection{Baseline Comparisons}
\label{sec:baselines}

We compare the proposed method against two baselines: the fully centralised controller of~\cite{bray}, and MAPPO, a natively CTDE on-policy multi-agent algorithm, for which we adopt the weight-shared formulation.
Besides comparing controller performance, these experiments test whether transfer to unseen payload geometries, without explicit payload geometry or pre-specified mounting-to-reference offsets at deployment, extends beyond our distillation algorithm.

The MAPPO policy is trained on the same population of environments used for \textit{teacher} training and \textit{student} distillation.
Its \textit{critic} network receives the same observations as our \textit{teacher} policy, while its \textit{actor} network receives the same observations as our \textit{student} policy.
Following the weight-sharing paradigm of MAPPO, the same actor network is deployed on both agents during training, so that the algorithm returns a single decentralised policy shared by both agents.
The training environment, rewards, termination conditions, and curriculum are otherwise identical to those used for the \textit{teacher}.
We use the fully centralised controller presented in~\cite{bray} as an additional baseline.
During evaluation, we additionally terminate episodes upon collision for all methods, alongside the termination conditions used during training.

\begin{figure*}[t]
    \centering
    \includegraphics[width=\textwidth]{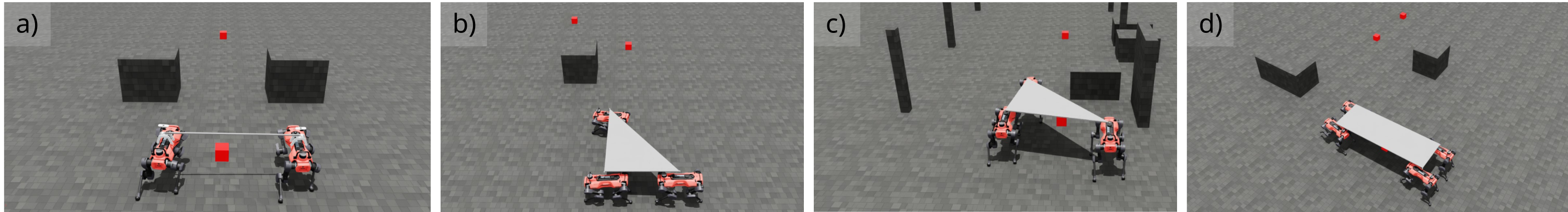}
    \caption{Baseline scenarios: (a) corridors of varying width;
    (b,c) triangular payload in two configurations;
    (d) rectangular payload.}
    \label{fig:baseline}
\end{figure*}

The three controllers (\textbf{Ours}, MAPPO, Centralised) are compared over six experiments, illustrated in Fig.~\ref{fig:baseline}, spanning team sizes $N = 2,\,3,\,4$.
In the \textit{Corridor} experiments (\textit{C200}, \textit{C250} and \textit{C300} in Table~\ref{tab:results}), a system of two agents carrying a $2\,\mathrm{m} $ bar is commanded to walk $6\,\mathrm{m}$ forward while crossing a corridor of width $200$, $250$ and $300\,\mathrm{cm}$, respectively.
The \textit{Triangle} experiments ( \textit{Tri-left} and \textit{Tri-right} in Table~\ref{tab:results}) employ three agents carrying a triangular frame with sides of $150$, $200$ and $250\,\mathrm{cm}$, 
while the \textit{Rectangle} experiment (\textit{Rect} in Table~\ref{tab:results}) employs four agents carrying a rectangular frame with sides of $100$ and $300\,\mathrm{cm}$.
The \textit{object reference point} is equidistant from the mounting points, except in \textit{Tri-right}, where its placement matches the hardware setup.

For each experiment, all $100$ trials start from identical initial conditions, shared across methods, and differ only in the noise added to the observation vectors.
They are carried out in the IsaacSim simulator, the same simulator used to train the different controllers.
The command-tracking error $MSE_v$ reported in Table~\ref{tab:results} is the mean squared error between the commanded and normalised actual linear $xy$ velocity of the \textit{object} frame.
Coordination is quantified by the kinematic internal-force proxy $\varepsilon_{int}$ defined in Eq.~\eqref{eq:int-force-proxy}.
Both quantities are first averaged over each episode up to termination and then over all $100$ trials.
Task completion is assessed through the time to goal $t_{goal}$, averaged over successful trials only; the success rate (SR), reported as the number of successful trials out of $100$; 
and episode progress \textit{Prog}, defined as the fraction of the nominal path completed before termination and averaged over all $100$ trials.

\begin{table}[t]
\centering
\setlength{\tabcolsep}{3pt}
\caption{Comparison of the three controllers across the scenarios in Fig.~\ref{fig:baseline}, with $100$ trials per configuration.
Metrics assess command tracking ($MSE_v$), coordination ($\varepsilon_{\mathrm{int}}$, in $\mathrm{m/s}$), and task completion ($t_{\mathrm{goal}}$, SR, and Prog.).
Averaged quantities are reported as means with standard deviations in subscript; $t_{\mathrm{goal}}$ includes successful trials only, while other averages include all trials.}\label{tab:results}
\begin{tabular}{lcccccc}
\toprule
\toprule
Method & Exp. & $\mathrm{MSE}_v$ & $\varepsilon_{\mathrm{int}}$ [$\times 10^{-2}$] & $t_{\mathrm{goal}}$ [s] & SR & \textit{Prog} \\
\midrule
\midrule
Centr & \multirow{3}{*}{\textit{C300}}  & $0.24_{\pm 0.07}$ & $\mathbf{0.79}_{\pm 0.09}$ & $\mathbf{12.70}_{\pm 0.40}$ & 94 & $0.95_{\pm 0.19}$ \\
MAPPO &                        & $0.15_{\pm 0.02}$ & $8.71_{\pm 0.46}$ & $21.76_{\pm 0.65}$ & \textbf{100} & $\mathbf{1.00}_{\pm 0.00}$ \\
\textbf{Ours}  &                        & $\mathbf{0.08}_{\pm 0.01}$ & $4.42_{\pm 0.23}$ & $20.03_{\pm 0.27}$ & \textbf{100} & $\mathbf{1.00}_{\pm 0.00}$ \\
\midrule
Centr & \multirow{3}{*}{\textit{C250}}  & $0.37_{\pm 0.15}$ & $\mathbf{0.98}_{\pm 0.29}$ & $\mathbf{14.21}_{\pm 0.90}$ & 90 & $0.92_{\pm 0.25}$ \\
MAPPO &                        & $0.18_{\pm 0.02}$ & $9.34_{\pm 0.61}$ & $22.27_{\pm 0.72}$ & \textbf{100} & $\mathbf{1.00}_{\pm 0.00}$ \\
\textbf{Ours}  &                        & $\mathbf{0.10}_{\pm 0.01}$ & $5.13_{\pm 0.24}$ & $21.98_{\pm 0.33}$ & \textbf{100} & $\mathbf{1.00}_{\pm 0.00}$ \\
\midrule
Centr & \multirow{3}{*}{\textit{C200}}  & $0.52_{\pm 0.18}$ & $\mathbf{1.27}_{\pm 0.48}$ & $\mathbf{15.69}_{\pm 1.48}$ & 82 & $0.87_{\pm 0.29}$ \\
MAPPO &                        & $0.29_{\pm 0.08}$ & $12.62_{\pm 1.14}$ & $20.88_{\pm 0.81}$ & 2 & $0.34_{\pm 0.09}$ \\
\textbf{Ours}  &                        & $\mathbf{0.15}_{\pm 0.01}$ & $5.99_{\pm 0.21}$ & $26.39_{\pm 0.51}$ & \textbf{100} & $\mathbf{1.00}_{\pm 0.00}$ \\
\midrule
\midrule
MAPPO & \multirow{2}{*}{\textit{Tri-left}}   & $\mathbf{0.22}_{\pm 0.02}$ & $18.82_{\pm 0.89}$ & $\mathbf{48.88}_{\pm 1.29}$ & 76 & $0.93_{\pm 0.12}$ \\
\textbf{Ours}  &                        & $0.40_{\pm 0.03}$ & $\mathbf{17.70}_{\pm 0.28}$ & $61.64_{\pm 1.84}$ & \textbf{100} & $\mathbf{1.00}_{\pm 0.00}$ \\
\midrule
MAPPO & \multirow{2}{*}{\textit{Tri-right}}   & $\mathbf{0.23}_{\pm 0.06}$ & $\mathbf{16.20}_{\pm 0.03}$ & $\mathbf{26.11}_{\pm 1.59}$ & 35 & $0.64_{\pm 0.28}$ \\
\textbf{Ours}  &                        & $0.27_{\pm 0.02}$ & $22.05_{\pm 0.70}$ & $26.59_{\pm 0.93}$ & \textbf{100} & $\mathbf{1.00}_{\pm 0.00}$ \\
\midrule
\midrule
MAPPO & \multirow{2}{*}{\textit{Rect}}  & $\mathbf{0.06}_{\pm 0.01}$ & $25.47_{\pm 1.46}$ & -- & 0 & $0.74_{\pm 0.02}$ \\
\textbf{Ours}  &                        & $0.18_{\pm 0.02}$ & $\mathbf{18.61}_{\pm 0.37}$ & $\mathbf{33.31}_{\pm 1.51}$ & \textbf{100} & $\mathbf{1.00}_{\pm 0.00}$ \\
\bottomrule
\bottomrule
\end{tabular}
\end{table}

We first consider the two-agent experiments, which allow a direct comparison of all three controllers.
As shown in Table~\ref{tab:results}, the centralised controller (Centr) attains the lowest $\varepsilon_{int}$ in all two-agent experiments, by a factor of roughly $5$ to $11$ with respect to the decentralised controllers.
This coordination advantage is expected, since the controller observes the full system state and jointly selects both agents' actions.
We therefore use it to assess the coordination cost of decentralised execution.
However, as the corridor narrows from \textit{C300} to \textit{C200}, the success rate of the centralised controller decreases from $94/100$ to $82/100$, while its mean progress decreases from $0.95$ to $0.87$.
Moreover, this controller is tied to the team configuration used during training, limiting its scalability and generalisation.
We thus restrict its evaluation to $N=2$.
Now focusing the comparison on the two decentralised controllers, our \textit{student} attains lower $\varepsilon_{int}$ and $MSE_v$ than MAPPO in all three \textit{Corridor} experiments, and it is the only controller to reach the goal in all $100$ trials of every two-agent experiment.
MAPPO performance degrades as the corridor narrows, completing all trials in \textit{C300} and \textit{C250} but only $2$ in \textit{C200}, where its mean progress is $0.34$.
Since the reported metrics are evaluated only up to episode termination, the \textit{C200} values for MAPPO predominantly characterise its behaviour before collision; nevertheless, our policy achieves lower values for both metrics while completing all trials.

We next consider the \textit{Tri-left}, \textit{Tri-right}, and \textit{Rect} experiments, which evaluate generalisation to unseen team sizes and payload geometries.
As shown in Table~\ref{tab:results}, our policy succeeds in all $100$ trials of each experiment, whereas MAPPO succeeds in $76$ \textit{Tri-left} trials, $35$ \textit{Tri-right} trials, and none of the \textit{Rect} trials, achieving a mean progress of $0.74$ in the latter.
MAPPO achieves lower $MSE_v$ in all three experiments, while our method achieves lower $\varepsilon_{int}$ in \textit{Tri-left} and \textit{Rect}, but a higher value in \textit{Tri-right}.
Both $MSE_v$ and $\varepsilon_{int}$ are averaged only up to episode termination, so lower values on trajectories ending in collision do not necessarily indicate superior task-level performance.
Our policy temporarily deviates from the commanded direction to reorient the payload around obstacles, increasing the tracking error.
These avoidance manoeuvres may also require transient increases in commanded velocity incompatibility.
The results therefore suggest that our policy more effectively balances command tracking, inter-agent coordination, and collision avoidance, achieving reliable task completion.
We hypothesise that our method's robustness advantage over MAPPO stems partly from the different learning problems solved by the two approaches.
Our \textit{student} learns through supervised distillation from a frozen centralised \textit{teacher} that has already acquired a coordinated collision-avoidance strategy.
MAPPO must instead discover a decentralised strategy directly through reinforcement learning, while its centralised \textit{critic} is learned concurrently.
Distillation from an already coordinated policy may ease the acquisition of effective avoidance behaviours, contributing to our method's advantage over MAPPO.
Despite this performance gap, MAPPO's successful trials with $N>2$ suggest that the proposed training and observation formulation extends beyond our distillation-based method.

Simulation experiments with team size $N>4$ are reported in the supplementary material; these include a team of 10 agents carrying an L-shaped object resembling a couch.

%% file: chapters/conclusions.tex
\section{Conclusions}
In this paper, we presented a method-agnostic formulation for collaborative carrying with local collision avoidance, combining local observations of payload motion with training on two-agent systems carrying bars of varying lengths.
This formulation supports transfer to unseen payload geometries and larger teams with $N>2$ agents, without retraining or explicit geometry or mounting-offset information at deployment.
Within this formulation, we proposed a teacher-student distillation-based CTDE algorithm that learns a shared, locally executable policy.
Hardware experiments validate our controller with teams of $N=2$ and $N=3$ robots, as well as a mixed team of two robots and one human.
Baseline comparisons show that the fully centralised controller achieves the best coordination in the two-agent experiments but remains tied to its $N=2$ training configuration.
Using the same formulation, MAPPO also transfers to unseen payload geometries, achieving 76\% and 35\% success in the two $N=3$ scenarios.
However, it fails all $N=4$ trials due to obstacle collisions, whereas our policy achieves 100\% success in every evaluated baseline scenario.
Further simulation experiments demonstrate transfer of our policy to teams of up to $N=10$ agents, the largest team size evaluated in this study, without establishing an upper limit on scalability.

Two limitations follow from the proposed formulation.
First, generalisation to unseen payloads may be limited when the linear and angular velocity observations of the \textit{object reference point} fall outside the ranges experienced during training and distillation.
Larger distances between an agent's mounting point and the \textit{object reference point} can increase this risk by amplifying relative linear velocity observations during rotation.
Second, the learned collision-avoidance behaviour protects the agents and the \textit{object reference point}, but does not explicitly account for the full payload outline.
Consequently, an obstacle may strike a payload edge even when the agents and the reference point remain clear.

Future work should address both limitations.
The \textit{object reference point} velocity ranges covered during training and distillation could be expanded through higher agent velocity command limits.
To mitigate the second limitation, keeping the agents sufficiently close together can help reduce collisions with payload edges.
For additional protection, future work could introduce a non-zero safety radius $d_{s_i}$ around the \textit{object reference point} in the obstacle-distance penalty of~\cite{bray}.
Choosing this radius according to the maximum expected distance to the payload boundary would encourage greater clearance without explicitly observing the edges.
Finally, we intend to evaluate the system on rough terrain, where legged teams are expected to show their advantage over wheeled platforms.

%% file: chapters/appendix.tex
\appendix

\begin{table}[H]
\centering
\caption{Summary of all parameters introduced in the paper.}
\label{tab:method-parameters}
\renewcommand{\arraystretch}{1.2}
\setlength{\tabcolsep}{4pt}
\begin{tabular}{c|c||c|c}
\hline
$H \times W^t$ & 4 m $\times$ 6 m & $\{l_1, l_2, l_3, l_4\}$ & $\{1.5, 2.0, 2.5, 3.0\}$ m \\
$H \times W^s$ & 4 m $\times$ 4 m & $[d_1^{\min}, d_1^{\max}]$ & $[-0.25, 0.25]$ m \\
$h_{res}$ & 0.3 m & $[d_2^{\min}, d_2^{\max}]$ & $[-0.35, 0.35]$ m \\
\cline{1-2}
$\alpha_{tanh}$ & 0.8 & $[d_3^{\min}, d_3^{\max}]$ & $[-0.30, 0.30]$ m \\
$^{hl}\pi^t$ & [128, 128, 128], ELU & $[d_4^{\min}, d_4^{\max}]$ & $[-0.50, 0.50]$ m \\
\cline{3-4}
$^{hl}\pi^s$ & [128, 128, 128], ELU & $\Delta t$ & 0.05 s \\
\cline{1-2}
$d_{s_i}$ & 0.0 m & $d_{wp}$ & 0.5 m \\
\hline
\end{tabular}
\end{table}